%% file: cogarch.tex
\documentclass[10pt]{article}
\usepackage[preprint]{tmlr}

\usepackage[utf8]{inputenc}
\usepackage[T1]{fontenc}
\usepackage{graphicx,booktabs,amsmath,amssymb,xcolor,colortbl,multirow,array}
\usepackage{tikz}
\usetikzlibrary{arrows.meta,positioning,fit,backgrounds,shapes.geometric,calc}
\usepackage{caption}
\usepackage{float}
\usepackage{enumitem}
\usepackage{hyperref}
\hypersetup{colorlinks=true,linkcolor=black,citecolor=black,urlcolor=black}
\definecolor{ours}{gray}{0.93}
\definecolor{clog}{HTML}{2166AC}
\definecolor{ccre}{HTML}{C9A227}
\definecolor{cske}{HTML}{B2182B}
\definecolor{cemp}{HTML}{1B7837}
\definecolor{cco}{HTML}{4D4D4D}
\definecolor{cmem}{HTML}{762A83}

\input{numbers}

\title{CogArch: An Empirical Study of Human-Inspired\\Components in a Self-Improving Language Model Team}
\author{\name Arnav Gupta \email arnav@duvi.ai}

\begin{document}
\maketitle

\begin{abstract}
Language models, when repeatedly fine-tuned on their correct answers, can become
more accurate on some problems while losing the ability to solve others. We
build CogArch (Cognitive Architecture), a team made up of one small language
model whose design draws on how people solve problems. People often look at a
problem in several ways (logically, creatively, or emotionally) and draw on
memories of similar problems. CogArch therefore runs one model
(Qwen2.5-1.5B-Instruct) as four persona-prompted specialists and a coordinator
that learns which of their answers to submit, with an episodic memory of past
problems. The team is retrained on whether its answers were correct after every
100 practice problems. In 21 preregistered runs, we remove one component at a
time and compare the team on eight benchmarks with majority voting, multi-agent
debate, and mixture-of-agents. We find that the specialists together often hold
a correct answer that a single specialist misses, and the coordinator learns to
select it more often than majority voting. Without memory, the range of problems
that at least one specialist solves does not narrow during training, and the
trained team improves over its untrained version on all eight benchmarks. It
also has a higher average than the multi-call baselines, a lead that comes from
code. Personas add little to the range of answers and lower the accuracy of most
specialists. Contrary to our expectation, episodic memory lowers accuracy on
questions where a similar past problem is recalled, while other questions are
unaffected. Overall, our findings suggest that learning to select among several
answers helps a language model improve from its own outcomes, while recalling
raw past problems can lower its accuracy.
\end{abstract}

\begin{center}
\small
\textbf{Adapters:} \url{https://huggingface.co/duvi-ai/cogarch-adapters}\\
\textbf{Data:} \url{https://huggingface.co/datasets/duvi-ai/cogarch-runs}
\end{center}

\section{Introduction}

People combine different kinds of cognitive abilities to solve a problem. Distinct
networks in the human brain support language, reasoning, and social cognition
\citep{kanwisher2010,fedorenko2024,duncan2010,saxe2003}. The prefrontal cortex keeps the current goal in mind and sends signals that bias activity elsewhere in the brain toward it \citep{miller2001}. Large language models show far less of this organization, even though
some of their units do respond selectively to kinds of input.
\citet{alkhamissi2025llmlang}, for example, located language-selective units in
18 language models and showed that ablating them causes large deficits on
language tasks, while units for reasoning and social inference appeared only in
some models. Such specialization remains implicit and hard to control
\citep{alkhamissi2026micro}. A related problem appears when a model learns from
its own outputs. STaR \citep{zelikman2022} and ReST$^{EM}$ \citep{singh2024rest} fine-tune a model on its own correct answers. When a model is fine-tuned on its own outputs over repeated rounds, the answers tend to become less diverse, and the gains start to diminish \citep{subramaniam2025}. Reinforcement
learning can also narrow the range of problems a model solves
\citep{yue2025rlvr}.

\begin{figure}[t]
\centering
\resizebox{\linewidth}{!}{%
\begin{tikzpicture}[x=1mm, y=1mm,
  font=\sffamily\scriptsize, >={Stealth[length=1.7mm, width=1.3mm]},
  box/.style={draw=black!45, fill=white, rounded corners=2pt, align=center, minimum height=9mm, inner sep=2pt, line width=0.5pt},
  spec/.style={rounded corners=2pt, minimum width=21mm, minimum height=5.6mm, text=white, font=\sffamily\scriptsize\bfseries},
  lab/.style={font=\sffamily\scriptsize, text=black!70},
  arr/.style={->, line width=0.6pt, draw=black!65},
  marr/.style={->, line width=0.6pt, dashed, draw=cmem},
  panel/.style={draw=black!20, fill=black!2, rounded corners=4pt}]
\node[box, minimum width=14mm] (prob) at (0,0) {Practice\\problem};
\node[spec, fill=clog] (W) at (33, 10.5) {W\enspace logical};
\node[spec, fill=ccre] (X) at (33, 3.5) {X\enspace creative};
\node[spec, fill=cske] (Y) at (33, -3.5) {Y\enspace skeptical};
\node[spec, fill=cemp] (Z) at (33, -10.5) {Z\enspace empathetic};
\node[draw=black!35, rounded corners=3pt, fit=(W)(Z), inner sep=1.6mm] (S) {};
\node[anchor=north, inner sep=1.5pt, align=center] at (S.south) {\textbf{Specialists}\\[-1pt]{\tiny\itshape\color{black!55} several approaches}};
\node[box, minimum width=22mm] (check) at (64,0) {Group equal\\answers; for code,\\run each program\\on tests};
\node[box, minimum width=22mm, fill=cco, draw=none, text=white] (coord) at (93,0) {\textbf{Coordinator}\\picks W, X, Y, Z, or ``none''\\{\tiny\itshape\color{white!75!black} choosing}};
\node[box, minimum width=15mm] (world) at (119,0) {Grader\\correct or not};
\node[box, minimum width=17mm] (peer) at (146,0) {Partner team\\(same design)};
\node[draw=cmem, fill=cmem!8, cylinder, shape border rotate=90, aspect=0.22, minimum height=11mm, minimum width=24mm, align=center, line width=0.5pt] (mem) at (64,-27) {\textbf{Episodic memory}\\{\tiny\itshape\color{black!55} remembering}};
\draw[arr] (prob.east) -- (S.west |- prob.east);
\foreach \s in {W,X,Y,Z} \draw[arr] (\s.east) -- ++(4,0) |- (check.west);
\draw[arr] (check) -- (coord);
\draw[arr] (coord) -- (world);
\draw[<->, line width=0.6pt, draw=black!65] (world) -- node[lab, above, align=center, font=\sffamily\tiny] {share\\solved\\problems} (peer);
\draw[arr] (coord.north) -- (93,22) -- node[lab, above] {``none'': the specialists answer again (once per attempt)} (33,22) -- (S.north);
\draw[arr] (world.north) -- (119,28) -- node[lab, above] {wrong: try again (at most three attempts per problem)} (26,28) -- (26,16);
\draw[marr] (world.south) |- node[lab, below, pos=0.75, text=cmem, align=center] {store episode:\\problem, answers, outcome} (mem.east);
\draw[marr] (mem.west) -- node[lab, below, text=cmem, align=center] {recall up to 3\\similar episodes} (12,-27) -- (12,-6) -- (S.west |- 12,-6);
\begin{scope}[on background layer]
\node[panel, fit={(prob) (S) (peer) (mem) (0,36) (0,-38)}, inner sep=3mm] (day) {};
\end{scope}
\node[anchor=north west, font=\sffamily\small\bfseries, inner sep=2.5mm] at (day.north west) {Practice\textnormal{\scriptsize: 100 problems per team in each training cycle}};
\node[box, minimum width=40mm, minimum height=12mm] (credit) at (19,-68) {\textbf{Credit rules}: which\\specialist learns each problem\\{\tiny\itshape\color{black!55} surprise and competition}};
\node[box, minimum width=40mm, minimum height=12mm] (pairs) at (73,-68) {\textbf{Preference pairs}\\+ pairs replayed from earlier cycles\\+ the specialist's own correct answers};
\node[box, minimum width=40mm, minimum height=12mm] (dpo) at (127,-68) {\textbf{DPO + likelihood term}\\on each part's LoRA adapter\\{\tiny\itshape\color{black!55} consolidating}};
\draw[arr] (credit) -- (pairs);
\draw[arr] (pairs) -- (dpo);
\begin{scope}[on background layer]
\node[panel, fit={(credit) (dpo) (-7,-55) (153.5,-68)}, inner sep=3mm] (night) {};
\end{scope}
\node[anchor=north west, font=\sffamily\small\bfseries, inner sep=2.5mm] at (night.north west) {Training\textnormal{\scriptsize: after each cycle of practice}};
\draw[arr, line width=1pt] (50,0 |- day.south) -- node[lab, right] {the cycle's decisions and outcomes} (50,0 |- night.north);
\draw[arr, line width=1pt] (127,0 |- night.north) -- node[lab, right, align=left] {new adapters for the\\specialists and coordinator} (127,0 |- day.south);
\end{tikzpicture}}
\caption{\textbf{CogArch.} In each training cycle, a team of four specialists
and a coordinator practices on 100 problems. The specialists answer each
problem independently. Their answers are grouped and, for code, run on the
problem's example test and on test inputs the team writes. The coordinator
submits one answer by its letter, or sends the specialists back once with
``none''. The grader says only whether the submitted answer is correct, and a
team that is told it was wrong may try again, with at most three attempts per
problem. An episodic memory (dashed purple arrows) shows the specialists
similar problems from earlier practice; the no-memory condition removes it.
After the 100 problems, credit rules decide which specialist learns from each
problem, and every specialist and the coordinator are trained on their own
preference pairs. Gray italic labels name the human habit that each part was
designed after; the analogy guided the design and is not a claim about how
people or brains work.}
\label{fig:arch}
\end{figure}
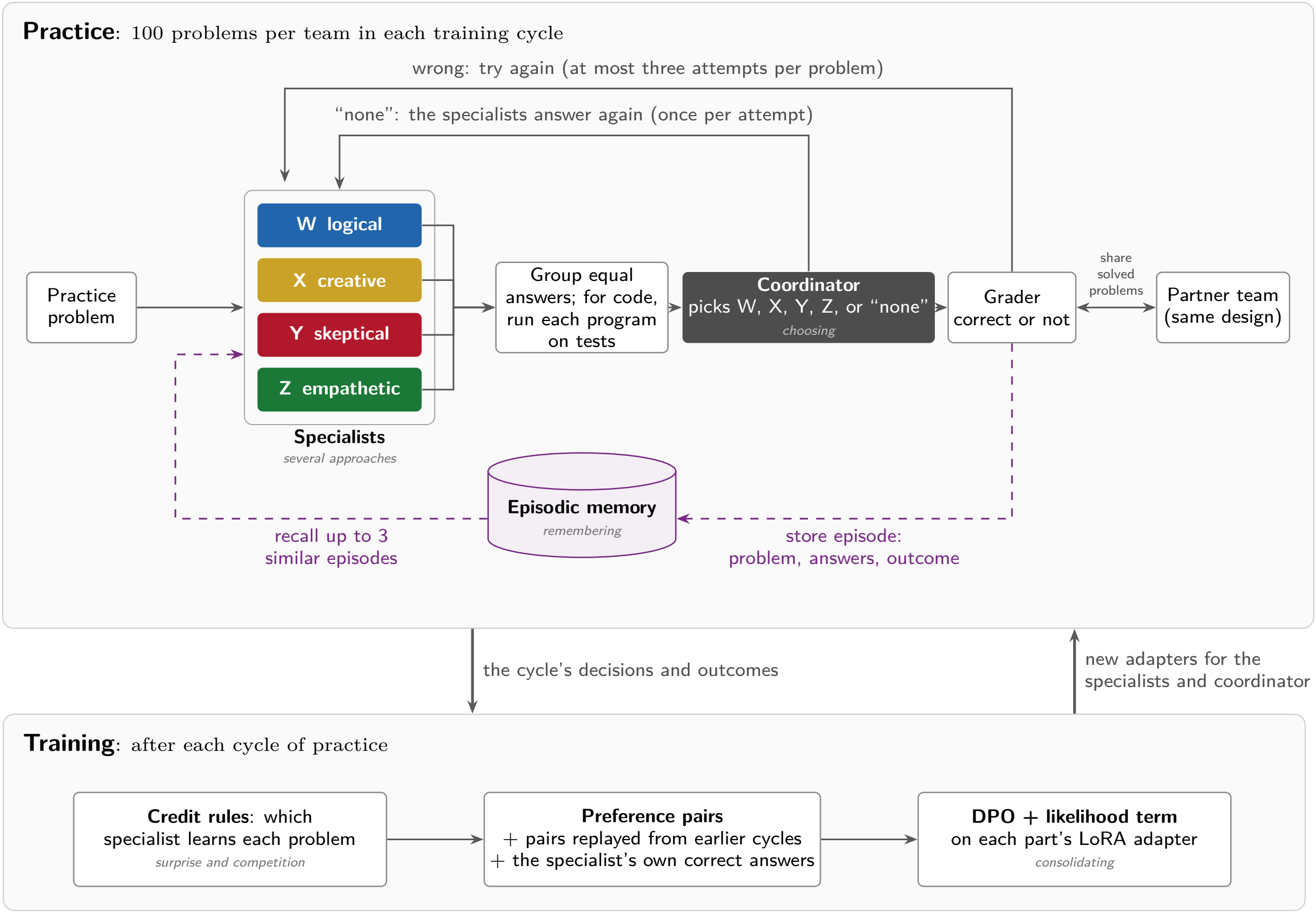

Two broad approaches make this specialization explicit. The first modifies the
architecture of a single network. MiCRo divides each layer of a pretrained model into four expert modules aligned with brain networks for language, logic, social
reasoning, and world knowledge \citep{alkhamissi2026micro}. This approach requires
a staged training curriculum that ends in large-scale supervised fine-tuning. The
second approach, which we follow, builds a team whose members take separate
roles. In CogArch, one base model (Qwen2.5-1.5B-Instruct; \citealp{qwen2025})
serves as four specialists with different personas and as a coordinator that
selects which specialist's answer to submit (Figure~\ref{fig:arch}). The design needs no architectural changes, and the only signal the team learns from is right or wrong. We hypothesize that keeping the specialists separate preserves
several lines of reasoning that training a single network would merge.

CogArch improves through alternating cycles of practice and training. In each cycle, a team works through 100 problems, and a grader tells it only whether each submitted answer is right or wrong. The team gets three tries at each problem. People remember
specific past experiences \citep{tulving1972}. We therefore give the team an
episodic memory that stores each practice problem with the team's answers and
their outcomes and adds similar past problems to the specialists' prompts. At
the end of each cycle, we train each specialist and the coordinator with direct
preference optimization (DPO; \citealp{rafailov2023}) on preference pairs drawn
from their own outcomes. Because people also learn from the successes and
failures of others \citep{bandura1977}, we train two teams in parallel. Each
team learns from the problems its partner solves, and neither has access to
reference solutions.

We preregistered our predictions and reporting rules before the main
experiments.\footnote{The preregistration (commit \texttt{019ffcd}, pushed on 17 November 2026 at 13:38 UTC, before the first main run; SHA-256 \texttt{7490be864627091bd8493ae3b51d5c55}\allowbreak\texttt{1d8543d7001ba8ddd280d190c945034d}) is available from the author on request.} To measure the contribution of each component, we compare the full
system with eight ablations, each of which removes or simplifies one component.
We train for five cycles in each of 21 runs and evaluate every team on eight
benchmarks covering code, mathematics, science, social reasoning, and emotional
understanding. As baselines, we use three established methods that query the
same base model several times per question: majority voting
\citep{wang2023sc}, multi-agent debate \citep{du2024}, and mixture-of-agents
\citep{wang2025moa}. After every cycle, we also compare the coordinator with
majority voting over the same four answers.

Our main finding is that the team's improvement comes mainly from learning to
select among its answers. Before training, the right answer is often among the four but loses the vote. This occurs on about one in
six held-out practice problems: at least one specialist is correct on 84\%,
while the majority answer is correct on 67\%. Training closes part of this gap, and the coordinator ends up choosing better than a vote. Without memory, the team keeps the diversity of its answers, and training improves it on every benchmark. Our predictions
for personas and memory are not supported. Personas barely widen the range of answers.
Memory hurts exactly where it is used, and some replies even answer the recalled problem rather than the new one.

These results come from one base model with 1.5 billion parameters. We use a
model of this size because it leaves room for improvement on every benchmark and
makes a study of 21 runs affordable. Whether the findings hold for larger models
remains to be tested.

We make the following contributions:
\begin{itemize}[leftmargin=*,itemsep=2pt]
\item We introduce CogArch, a team of specialists and a coordinator built on a
single base model, in which every component can be ablated
(Section~\ref{sec:arch}).
\item We conduct a preregistered ablation study of 21 runs on eight benchmarks,
with majority voting, multi-agent debate, and mixture-of-agents as baselines
(Sections~\ref{sec:setup} and~\ref{sec:results}).
\item We show that a coordinator trained only on binary feedback selects answers
better than majority voting over the same candidates, with a gain of
\ncoorddeltafinal{} points after five cycles in \ncoordwins{} of 21 runs
(Section~\ref{sec:choose}). Without memory, the trained team achieves the
highest average accuracy of all systems we evaluate. The margin is earned on code, where the coordinator can see test results for each program (Section~\ref{sec:baselines}).
\item We show that personas raise the share of problems solved by at least one
specialist by only about two points, and most specialists are less accurate with their persona than without it (Section~\ref{sec:personas}).
\item We show that episodic memory lowers accuracy by 8 to 22 points on the
questions for which it retrieves a similar past problem, with little change on
other questions. Some replies even answer the recalled problem (Section~\ref{sec:memory}).
\end{itemize}

\section{Related work}
\label{sec:related}

Each component of CogArch has precedents, which we review below. Most of these
studies examine one component at a time and only when the model answers. We
instead train all components together over several cycles and remove each one
in turn.

\paragraph{Several answers from one model.} The simplest way to use several
answers from one model is to sample them and submit the most common one, as
self-consistency does \citep{wang2023sc}. Accuracy grows with the number of
samples \citep{li2024more}, although not always monotonically
\citep{chen2024calls}. In multi-agent debate, copies of a model read each other's answers and revise their own over several rounds \citep{du2024}, or argue opposing sides before a judge \citep{liang2024}. Mixture-of-agents
instead passes the answers of several proposers to an aggregator that writes a
new one \citep{wang2025moa}. Later comparisons suggest that these methods add
less than first reported. Debate does not reliably outperform self-consistency and other ensembling methods \citep{smit2024mad}, and majority voting alone accounts for most of the gains
attributed to debate \citep{choi2025debate}. Aggregating several outputs of one
strong model often outperforms mixing different models \citep{li2025selfmoa}.
\citet{ferreira2026beyond} tested whether cognitive diversity among agents
drives these gains in small open models, and they rejected this hypothesis on
every axis they varied. Persona prompting in their study lowered accuracy. None
of these teams learns from its outcomes.

\paragraph{Choosing among answers.} Instead of pooling answers, a model can
learn to select one. LLM-Blender ranks candidates pairwise before fusing them
\citep{jiang2023blender}, and RouteLLM learns from preference data which model to
call \citep{ong2025routellm}. AggLM trains an aggregator with reinforcement
learning to recover correct answers that only a minority of samples hold
\citep{zhao2025agglm}. For code, execution gives a stronger signal than agreement
in text. CodeT runs candidate programs on tests generated by the same model
\citep{chen2023codet}, and MBR-exec selects the program whose outputs on test inputs agree most with those of the other samples \citep{shi2022mbrexec}. Our coordinator is a selector of this kind. Like CodeT, it uses test results, but it learns how to use them only from whether its own choices were correct.

\paragraph{Learning from one's own correct answers.} Several methods improve a
model without human labels by training it on the answers it gets right. STaR
fine-tunes a model on its own correct reasoning \citep{zelikman2022}. ReST and
ReST$^{EM}$ alternate between sampling and training on high-reward samples
\citep{gulcehre2023rest,singh2024rest}, and rejection-sampling fine-tuning
scales the same idea \citep{yuan2023rft}. Preference optimization
\citep{rafailov2023} with an added likelihood term improves reasoning over
several iterations \citep{pang2024}. Reinforcement learning on verifiable
rewards makes correct answers more likely but rarely adds new reasoning patterns, and it can narrow the set of problems a model solves \citep{yue2025rlvr}. Feedback matters
in this setting: without any external signal, models struggle to correct their
own reasoning \citep{huang2024selfcorrect}. Our team therefore receives a right-or-wrong signal for each submitted answer. The closest work to ours is multiagent
fine-tuning, which trains several copies of a model on the outcomes of their
debates and keeps their answers diverse for more rounds than a single model
\citep{subramaniam2025}. SiriuS builds a library of successful multi-agent
reasoning and trains each agent on it \citep{zhao2025sirius}. We add a learned
coordinator, an episodic memory, and personas, and we measure each of them in a
separate ablation.

\paragraph{Personas and specialization.} Role-play prompts can improve zero-shot
reasoning \citep{kong2024roleplay}. A study of 162 personas across nine models,
including Qwen2.5, found the opposite for objective tasks: personas in system
prompts did not improve performance \citep{zheng2024persona}. MiCRo builds
specialization into the weights instead, with modules aligned with brain
networks \citep{alkhamissi2026micro}. Our specialists share one base model. They
differ only in their prompts and in what each one learns from training.

\paragraph{Memory for language agents.} Generative agents keep a stream of
memories and retrieve them by recency, importance, and relevance
\citep{park2023}. Reflexion stores verbal lessons after failures
\citep{shinn2023}, ExpeL recalls similar past trajectories and extracted
insights \citep{zhao2024}, and MemGPT manages memory like an operating system
\citep{packer2023memgpt}. ReasoningBank distills general strategies from
successes and failures instead of storing raw trajectories
\citep{ouyang2026reasoningbank}. Recalled content can also mislead. Irrelevant
context distracts language models \citep{shi2023distract}. Agents with memory
also show experience following, in which a recalled record that resembles the
input pulls the output toward that record \citep{xiong2025memory}. Our memory
recalls raw episodes by similarity, and we measure its effect question by
question.

\paragraph{Ideas from human learning.} The view of a mind as many interacting parts goes back to the society of mind \citep{minsky1986}. CoALA brings the tradition of cognitive architectures to language agents and organizes them into memory modules, a structured action space, and a decision procedure \citep{sumers2024coala}.
Complementary learning systems theory proposes that a fast episodic memory and a
slow learner work together, with replay of past experience protecting older
knowledge \citep{mcclelland1995,kumaran2016}. Neural networks trained on one
task after another forget earlier tasks \citep{mccloskey1989,kirkpatrick2017},
and fine-tuned language models do too \citep{luo2023forgetting}. Replaying
earlier data during training reduces this forgetting \citep{rolnick2019}. For this reason, each specialist's training set in the full system includes pairs replayed from earlier cycles.

\section{CogArch}
\label{sec:arch}

CogArch is built on one base model, Qwen2.5-1.5B-Instruct \citep{qwen2025}.
Each specialist and the coordinator has its own LoRA adapter \citep{hu2022}, and
all of them are served with vLLM \citep{kwon2023}. Training proceeds in cycles:
in each cycle a team practices on 100 problems, and then every part is trained
on the outcomes of that practice. The design borrows four habits from human
learning: trying several approaches, choosing among them, remembering similar
problems, and consolidating what was practiced. These analogies guided the
design of the system we propose.

\paragraph{Specialists.} Four specialists receive the same problem, each
with its own persona prompt (\emph{logical}, \emph{creative}, \emph{skeptical},
or \emph{empathetic}), and answer independently at temperature 0.6. Each persona targets a different kind
of reasoning that our subjects call for. The logical specialist reasons step by
step, the skeptical specialist looks for traps and edge cases, the creative
specialist looks for other ways to frame the problem, and the empathetic
specialist attends to people's feelings and intentions. Before we performed the
main experiment, we ran a prompt study on 400 practice problems in which the
specialists also discussed their answers with each other. When the specialists
discussed their answers, the share of problems with at
least one correct answer fell from 83\% to between 74\% and 78\%, and accuracy
did not rise. The specialists therefore answer without discussion.

\paragraph{Coordinator.} The coordinator sees the problem and the
specialists' answers in random order under fixed letters (W, X, Y, and Z). For
code, it also sees how many of the problem's example test cases were passed by each
program and how the programs behave on six test inputs written by the team. It
replies with the letter of one specialist or with ``none'', which sends the
specialists back for one new set of answers. Its decoding is constrained to these options.
The coordinator is never told the subject of a problem or the specialists'
names. It therefore has to learn which specialist to trust on which kind of
problem from the outcomes of its own choices.

\paragraph{Practice and feedback.} During practice, the grader tells the team
only whether its submitted answer is correct. A team that is wrong tries
again, with a cap of three attempts. During evaluation, the team answers each question once and receives no feedback.

\paragraph{Episodic memory.} The memory stores one episode for each practice
problem. An episode holds the
problem and the team's last wrong answer with its reasoning. Once the team or
its partner has found the correct answer, the episode also holds that answer
and the reasoning that reached it. After each cycle, a reflection step adds a short note on what went wrong. It
does so only for episodes in which the team was wrong at least once and a
correct answer was later found. For a new problem, the
memory embeds the text with bge-small-en-v1.5 \citep{xiao2023} and recalls up
to three episodes whose similarity exceeds a cut-off set for each subject.
The cut-off is the 99.5th percentile of similarity between randomly paired
practice problems in that subject, and it ranges from 0.69 for science to 0.82
for social questions. Social questions share a template, so in pilot runs a single cut-off recalled
a past problem for 88\% of them but for only 6--7\% of mathematics and science
problems. An earlier version of the memory also stored
a separate list of written lessons, but in the pilot runs these were either specific to one problem
or generic, so we removed them.
The recalled episodes are added to all four specialists' prompts under the
heading ``Similar problems you have seen'', and the coordinator never sees them.
Each team keeps at most 2,000 episodes, and at evaluation the memory is read but
not written.

\paragraph{Training after each cycle.} After the 100 practice problems, credit
rules decide which specialist learns from each problem whose correct answer is
known. They follow two principles from the study of learning. The first is
surprise. For each specialist $s$ and subject $d$, the team keeps a record
$v_{s,d}$ of how often $s$ solves problems in $d$ on its own. The record starts
at 0.5 and is updated after each problem as a running average, in the form of a
reward prediction error \citep{schultz1997}:
\begin{equation}
v_{s,d} \leftarrow v_{s,d} + \alpha\,(o_s - v_{s,d}),
\label{eq:record}
\end{equation}
where $o_s=1$ if the first answer of $s$ was correct, $o_s=0$ otherwise, and
$\alpha=0.1$. A training pair counts twice when the outcome for the specialist
that learns it differs from its record by more than 0.5, so that unexpected
outcomes carry more weight.

The second principle is competition with balance. One specialist learns each
problem. Among the set $C$ of specialists whose first answer was correct, the
learner is
\begin{equation}
s^{*} = \operatorname*{arg\,max}_{s \in C}\Big[\,v_{s,d} + c\,\Big(\tfrac{1}{4} - w_s\Big)\Big],
\label{eq:winner}
\end{equation}
where $w_s$ is a running average of how often $s$ has been the learner (updated
like Equation~\ref{eq:record} with rate 0.05) and $c=0.5$. A specialist that
learns more than its share of problems is thus handicapped so that the others
still learn \citep{rumelhart1985,desieno1988,turrigiano2008}. When no
specialist was correct, $C$ contains all four, and the learner takes the correct
answer found by a teammate or by the partner team. In addition, a specialist
whose answer was submitted and wrong learns the correct one. A specialist that
learns an answer found by another first tries to reason its way to that answer,
as in the rationalization step of STaR \citep{zelikman2022}. If its reasoning
reaches the answer, it is trained on its own reasoning, and otherwise on the
reply that found the answer. To protect what each specialist learned before,
its training set also includes pairs replayed from earlier cycles and practice
pairs built from its own correct answers in every subject \citep{rolnick2019}.
Each of these two sets is at most half the size of the specialist's new pairs.
The coordinator is trained on single-letter pairs that set its actual choice
against an option it could have taken, preferring the one that was correct.

Every part is trained on its preference pairs $(x, y_w, y_l)$, in which $y_w$
is the preferred reply to prompt $x$ and $y_l$ the other. Following
\citet{pang2024}, we add a likelihood term on the preferred reply to the DPO
loss \citep{rafailov2023}:
\begin{equation}
\mathcal{L}(\theta) = -\log\sigma\!\left(\beta\log\frac{\pi_\theta(y_w\mid x)}{\pi_{\mathrm{ref}}(y_w\mid x)} - \beta\log\frac{\pi_\theta(y_l\mid x)}{\pi_{\mathrm{ref}}(y_l\mid x)}\right) - \frac{\lambda}{|y_w|}\log\pi_\theta(y_w\mid x),
\label{eq:loss}
\end{equation}
where $\pi_\theta$ is the base model with the part's LoRA adapter, $\sigma$ is
the logistic function, $\beta=0.1$ and $\lambda=1$. The reference model
$\pi_{\mathrm{ref}}$ is the base model without an adapter. Each cycle continues
training the adapter from the previous cycle, but the reference stays fixed,
whereas \citet{pang2024} use the model from the previous iteration. We implement
the loss in TRL \citep{trl}. If a team's accuracy on held-out practice problems
falls more than ten points below its best, the team discards that cycle's new
adapters.

\paragraph{Two teams.} Each run trains two teams with different seeds that share
the problems they solve, so that a problem solved by one team becomes training
material for the other. Multiagent fine-tuning likewise trains several copies of one model on data that the group produces \citep{subramaniam2025}.

\section{Experimental setup}
\label{sec:setup}

\paragraph{Conditions.} Table~\ref{tab:conditions} lists every condition, and
each one changes a single thing in the full system. We ran six conditions
with three seeds each. These are the full system, its four main ablations, and
a version with one team instead of two. The main ablations remove memory, replace the
personas with one neutral prompt, simplify the credit rules, or stop the two
teams from sharing. We ran three smaller ablations with one seed each, for 21
runs in total. Every run trains for
five cycles of 100 practice problems per team.

\begin{table}[t]
\centering
\small
\caption{\textbf{Conditions and baselines.} Every condition changes one thing
in the full system. The baselines use the same untrained base model.}
\label{tab:conditions}
\input{tables/conditions}
\end{table}

\paragraph{Predictions.} The preregistration states one prediction for each
component: the full system scores higher on the benchmarks than the condition
without that component. It also states that the coordinator should choose at
least as well as majority voting over the same answers. We report every result
against these predictions, including those that fail.

\paragraph{Practice problems.} Practice problems come in equal numbers from
four subjects. Code problems are the MBPP problems \citep{austin2021} that are
not in the MBPP+ evaluation set, and the other problems come from the training
splits of GSM8K \citep{cobbe2021}, ARC-Challenge \citep{clark2018}, and Social IQa
\citep{sap2019}. A separate held-out practice set of 25 problems per subject
measures each team after every cycle, with two samples per problem. No
benchmark question is used in practice.

\paragraph{Benchmarks.} We evaluate on the 164 HumanEval problems
\citep{chen2021} and the 378 MBPP problems in the EvalPlus set
\citep{liu2023evalplus,evalplusrepo}, scored on their original tests. We also
use GSM8K, MATH-500 \citep{hendrycks2021,lightman2024}, ARC-Challenge, and Social
IQa. EmoBench \citep{sabour2024} contributes two parts, emotional understanding
(EU) and emotional application (EA). The six benchmarks without code use fixed subsets of 300 questions, except
EmoBench-EA with 200. Social IQa uses the validation split because its test
labels are hidden. Each EmoBench-EU scenario asks for an emotion and for its cause, which we treat as two questions. We use the English questions and score one answer per question, whereas the EmoBench protocol takes a majority vote over five samples for each of four orderings of the options. Every system
answers each question once.

\paragraph{Grading.} Code is graded by running the tests. Other answers are
graded by xVerify-3B-Ia \citep{chen2025xverify}, which judges the full reply
against the reference. Its training data include GSM8K and MATH. ARC appears only in its held-out
evaluation, and Social IQa and EmoBench appear in neither. We therefore also score every answer with a
rule-based grader that extracts the chosen option, and we read a sample of
Social IQa replies by hand (Appendix~\ref{app:grader}). The two graders agree
on 97.9\% of the 11,700 Social IQa answers given by the trained teams, and
every conclusion we draw about Social IQa holds under both.

\paragraph{Baselines.} We compare against the untrained team, which is the full
system before any training, and against five methods on the untrained base
model. These are a single greedy call and majority voting over
five and over nine samples \citep{wang2023sc}. The other two are mixture-of-agents
with four proposers and one aggregator \citep{wang2025moa} and debate with three
agents over two rounds \citep{du2024}. The sampled baselines use temperature 0.7. They make between
one and nine model calls per question, and a trained team makes \nfullcalls{} on
average.

\paragraph{Measures of selection.} On the held-out practice set, let
$a_{i,s}\in\{0,1\}$ indicate whether specialist $s$ answers problem $i$
correctly on the first attempt, for $N$ problems and the four specialists in
$S$. We define coverage as the share of problems on which at least one
specialist is correct, and the accuracy of a randomly picked specialist as the
mean over specialists:
\begin{equation}
\mathrm{Cov} = \frac{1}{N}\sum_{i=1}^{N}\max_{s\in S} a_{i,s},
\qquad
\mathrm{Rand} = \frac{1}{N}\sum_{i=1}^{N}\frac{1}{|S|}\sum_{s\in S} a_{i,s}.
\label{eq:coverage}
\end{equation}
$A_{\mathrm{coord}}$ is the accuracy of the answer the coordinator picks, and
$A_{\mathrm{vote}}$ that of the largest group of matching answers among the
same four. Coverage bounds both. The share of the gap between voting and
coverage that the coordinator recovers is
\begin{equation}
G = \frac{A_{\mathrm{coord}} - A_{\mathrm{vote}}}{\mathrm{Cov} - A_{\mathrm{vote}}},
\label{eq:gap}
\end{equation}
which we compute for each run after five cycles and average over runs.

\paragraph{Statistics.} We report the mean and standard deviation over seeds, and every run is listed in Appendix Table~\ref{tab:seeds}.
Differences between conditions are tested with Welch's $t$-test over seeds,
which has little power with three seeds per side. Comparisons on the same
items are paired: the coordinator against majority voting is tested over runs,
and runs with and without memory are compared question by question. We call a difference significant only when $p<0.05$, and we do
not correct for multiple comparisons.

\paragraph{Preregistration and deviations.} The preregistration fixed the conditions, the measures, and the reporting rules in advance, and we report every result the runs produced. The preregistration also records two design decisions that followed the prompt study. Discussion between specialists was removed. The coordinator was also given
every choice instead of only breaking ties in a majority vote, and majority
voting over the same answers was kept as a comparison. During the main runs, several runs stopped
because cloud hosts restarted, one training job ran out of GPU memory, and one
grader host restarted. Each stopped run was resumed from the end of its last
finished cycle with its saved adapters, memory, and records. Runs that stopped during their final benchmarks kept the benchmarks they had
completed. The final benchmarks of the full condition were run on different
machines from its training. None of these changes alters what is trained or measured.

\section{Results}
\label{sec:results}

We first compare the trained teams with the baselines and then examine each
component in the order of the claims in the introduction.

\begin{table}[t]
\centering
\scriptsize
\setlength{\tabcolsep}{3.2pt}
\caption{\textbf{Main results.} Accuracy (\%) on each benchmark, as the mean
over seeds with the standard deviation as a subscript (number of seeds in
brackets). Code is scored on the original tests. Bold marks the best and
underlining the second best system on each benchmark. Shaded rows are the full
system and the same system without memory. The trained team without memory
has the highest average, and its lead over voting comes from the two code
benchmarks.}
\label{tab:main}
\resizebox{\linewidth}{!}{\input{tables/main}}
\end{table}

\subsection{Main results}
\label{sec:baselines}

On code the trained teams lead by a wide margin (Table~\ref{tab:main} and Appendix Figure~\ref{fig:main}). After
five cycles the full system reaches \nfullmbpp\% on MBPP and \nfullhumaneval\% on
HumanEval. Majority voting over nine samples reaches \nmajorityninembpp\% and
\nmajorityninehumaneval\%, mixture-of-agents \nmoafivembpp\% and
\nmoafivehumaneval\%, and debate \ndebatesixmbpp\% and \ndebatesixhumaneval\%.
Part of this lead comes from how the team selects programs. The coordinator sees each program's test results, much as CodeT and MBR-exec select programs by
execution \citep{chen2023codet,shi2022mbrexec}. Majority voting can only compare
program text, which rarely matches exactly, and it falls below a single call on
both code benchmarks. About two thirds of the team's lead on MBPP over
nine-sample voting is already present before training, since the untrained
team scores \nuntrainedmbpp\%. We did not run an execution-based selection
baseline, so the code results show that the team uses execution well, not that
it beats the best execution-based methods.

Outside code, majority voting over nine samples is ahead. It reaches
\nmajorityninegsmeightk\% on GSM8K, \nmajorityninemathfivehundred\% on MATH-500,
and \nmajorityninearcchallenge\% on ARC-Challenge. The full system reaches
\nfullgsmeightk\%, \nfullmathfivehundred\%, and \nfullarcchallenge\%. Debate and
mixture-of-agents are also ahead of the full system on these three benchmarks.
Averaged over all eight benchmarks, the full system (\nfullavg\%) is level with
its untrained version (\nuntrainedavg\%) and below nine-sample voting
(\nmajoritynineavg\%). The team without memory reaches \nnomemoryavg\%, the highest average of any system we test, thanks to code. On the six
benchmarks without code, the team without memory averages 62.2\%, against 62.0\%
for a single call and 65.4\% for nine-sample voting. A trained team makes
\nfullcalls{} model calls per question, fewer than nine-sample voting and slightly
more than five-sample voting and mixture-of-agents
(Appendix Figure~\ref{fig:cost}).

\subsection{Trying again after a wrong answer helps a little}
\label{sec:retry}

During practice, a wrong answer can be retried (Section~\ref{sec:arch}). Over the 500 practice problems of each of
the 39 teams, the first submission is correct on 68.9\%, and later attempts
raise this to 73.3\%. A second or third attempt corrects 14.4\% of the wrong
first submissions, most of them at the second attempt (10.2\%). This share fell
from 19.7\% in the first cycle to between 11\% and 12\% in the last three,
although the practice problems differ from cycle to cycle. Retries happen only
during practice, so they do not affect the benchmark results. Being told that
an answer is wrong thus lets the team recover some of its errors, and the
effect did not grow over the cycles we observed.

\begin{figure}[t]
\centering
\includegraphics[width=\linewidth]{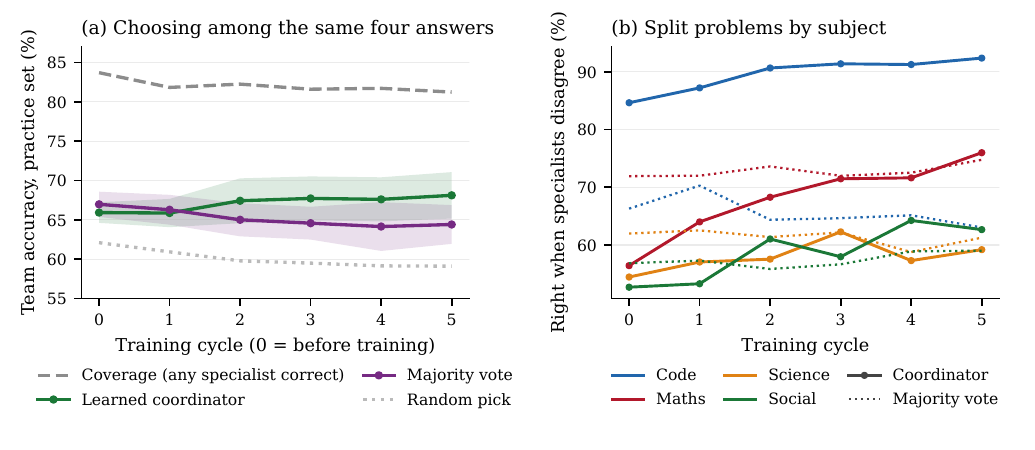}
\caption{\textbf{With training, the coordinator overtakes majority voting, but most correct answers that the team produces still go unsubmitted.}
(a)~Accuracy on held-out practice problems after each training cycle when one
of the same four answers is chosen by the learned coordinator, by majority vote,
or at random, and coverage, the share of problems on which at least one answer
is correct; mean over 21 runs, bands one standard deviation. (b)~Problems on
which the specialists disagree, by subject. Solid lines show the coordinator
and dotted lines majority voting; the coordinator gains most on code.}
\label{fig:coord}
\end{figure}

\subsection{Learning to choose beats voting}
\label{sec:choose}

Before training, a vote often throws away a correct answer that one of the specialists found. On held-out practice problems, averaged over all 21
runs, at least one specialist is correct on 83.7\% of problems (coverage, Equation~\ref{eq:coverage}). A specialist picked at random is correct on 62.1\%, and the most
common answer on 67.0\% (Figure~\ref{fig:coord}a). On about one problem in six,
a correct answer is present in the team but is not the most common one. Coverage
is an upper bound on what any rule for choosing among the four answers can
reach.

Training does not widen this range of answers. After five cycles, coverage has
fallen to \noraclefinal\% on average and the accuracy of a randomly picked
specialist to \nrandfinal\%. The team without memory is the exception, since its
coverage rises from 84.2\% to 85.0\% and its randomly picked specialist from
61.9\% to 62.8\%. Most of the coverage does not depend on the personas either,
because four specialists with one neutral prompt reach 82.2\% before training
(Section~\ref{sec:personas}).

We compare the coordinator's pick with majority voting over exactly the same
four answers after every cycle (Figure~\ref{fig:coord}a). Before training, the
coordinator chooses slightly worse than a vote (\ncoordstart\% against
\nmajstart\%). After five cycles, it reaches \ncoordfinal\% against \nmajfinal\%
for voting. This gain of \ncoorddeltafinal{} points holds in \ncoordwins{} of
the 21 runs (paired $t$-test over runs, $p=\npcoord$). The coordinator recovers \nheadroom\% of the gap between voting and coverage ($G$ in Equation~\ref{eq:gap}).
This measure resembles the performance gap recovered that
\citet{ong2025routellm} use to evaluate learned routers. Most of the correct answers that the team produces but
does not submit therefore remain unclaimed.

The gain is largest where answers can be checked (Figure~\ref{fig:coord}b). On
code problems on which the specialists disagree, the coordinator picks a correct
answer \nsplitcodecoord\% of the time after five cycles, against
\nsplitcodemaj\% for the largest group of matching answers. On mathematics it
starts well below voting (\nsplitmathscoordstart\%) and catches up by the fifth
cycle (\nsplitmathscoord\% against \nsplitmathsmaj\%). It ends ahead on social
questions (\nsplitsocialcoord\% against \nsplitsocialmaj\%) and behind on science
(\nsplitreasoningcoord\% against \nsplitreasoningmaj\%). The coordinator never
sends the team back with ``none'' in the first cycle, and it does so on 8.2\% of
practice decisions over all five cycles. It also develops a preference for the
creative specialist, which it picks on 34--40\% of problems in every subject,
against 15--30\% for each of the others (Appendix~\ref{app:extra}).

\begin{figure}[t]
\centering
\includegraphics[width=\linewidth]{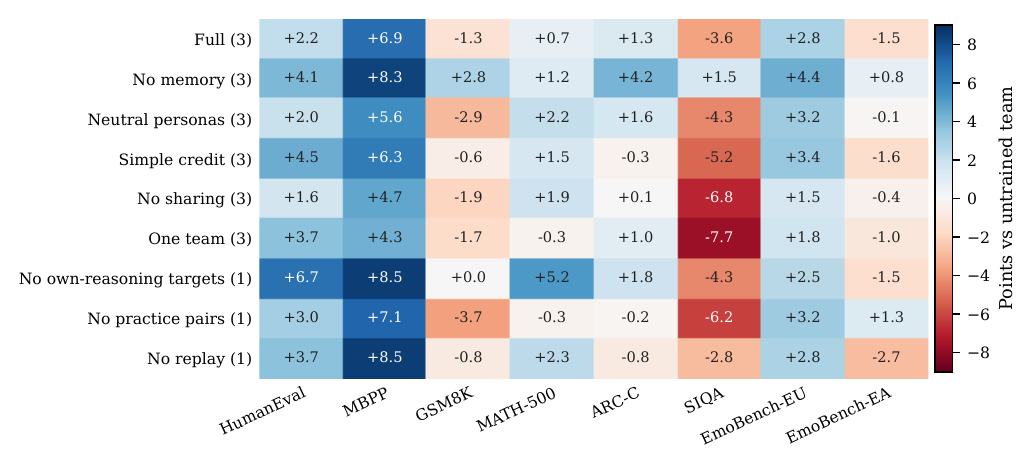}
\caption{\textbf{Code improves in every condition, and social reasoning falls
in every condition except the one without memory.} Change in accuracy against
the untrained team after five training cycles, mean over seeds (number of
seeds in brackets).}
\label{fig:ablations}
\end{figure}

\subsection{Training improves selection more than the specialists}
\label{sec:training}

How much training helps depends on whether the team also has memory. The full
system ends above its untrained version on five of the eight benchmarks and
below it on GSM8K, Social IQa, and EmoBench-EA. The team without memory ends
above its untrained version on all eight. On held-out practice problems it
climbs from \ncurvenomemstart\% to \ncurvenomemend\%, while the full system
climbs from \ncurvefullstart\% to \ncurvefullend\% (Appendix
Figure~\ref{fig:curves}). Code improves in every condition, and every one of
the 21 runs ends above the untrained team on MBPP (Figure~\ref{fig:ablations}).

The specialists, scored alone, show where the gain on code comes from. Three of
the four trained specialists in the full system are worse programmers than
before training, and the fourth changes by less than one point (Appendix
Table~\ref{tab:specialists}). The logical specialist, for instance, falls from
\nlogicalcodeuntrained\% to \nlogicalcodetrained\% averaged over HumanEval and
MBPP. On held-out practice problems, averaged over all runs, some specialists
improve in particular subjects. The empathetic specialist gains 6.2 points on
social questions, and the creative specialist gains 5.1 points on mathematics
and 5.0 on social questions. The skeptical specialist loses 4.0 points on code
and 4.1 on mathematics. The team's gain on code thus comes from choosing among
programs with the help of tests, not from specialists that each became better
programmers.

\begin{figure}[t]
\centering
\includegraphics[width=\linewidth]{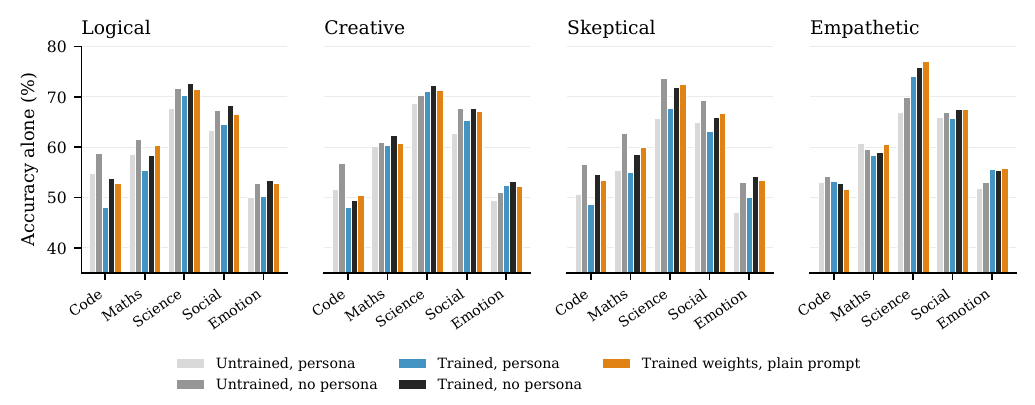}
\caption{\textbf{Most specialists do better without their persona, and the trained specialists keep their social reasoning when tested without memory.}
Each specialist alone, averaged over the three full-system runs and over the
benchmarks in each group. Full numbers are in Appendix
Table~\ref{tab:specialists}.}
\label{fig:specialists}
\end{figure}

\subsection{Personas do little for diversity}
\label{sec:personas}

The personas were meant to make the specialists' answers differ, but they
widen the range of answers only slightly. Coverage with personas exceeds coverage with four
neutral prompts by about two points before training (84.2\% against 82.2\%) and
after five cycles (80.9\% against 78.7\%), so the gap did not grow with
training. The personas also cost accuracy. In the full-system runs, we score each
specialist alone with and without its persona. Removing the
persona raises accuracy in 28 of 32 specialist and benchmark pairs before
training and in 27 of 32 after training, by 3.3 and 2.5 points on average
(Figure~\ref{fig:specialists}). At the level of the team the two effects
roughly cancel. The team with neutral prompts has the same average as the full
system (61.6\%), with higher scores on MATH-500 and EmoBench-EA and lower scores
on GSM8K and MBPP (Table~\ref{tab:main}).

These results extend two earlier findings. \citet{zheng2024persona} found that
personas do not help single models on objective tasks, and
\citet{ferreira2026beyond} found that persona diversity does not drive the
gains of multi-agent debate. Both studies examined models at the moment of
answering. We find the same in a team trained on its own outcomes for five
cycles, in which each persona had the chance to become a specialist and largely
did not.

\begin{figure}[t]
\centering
\includegraphics[width=\linewidth]{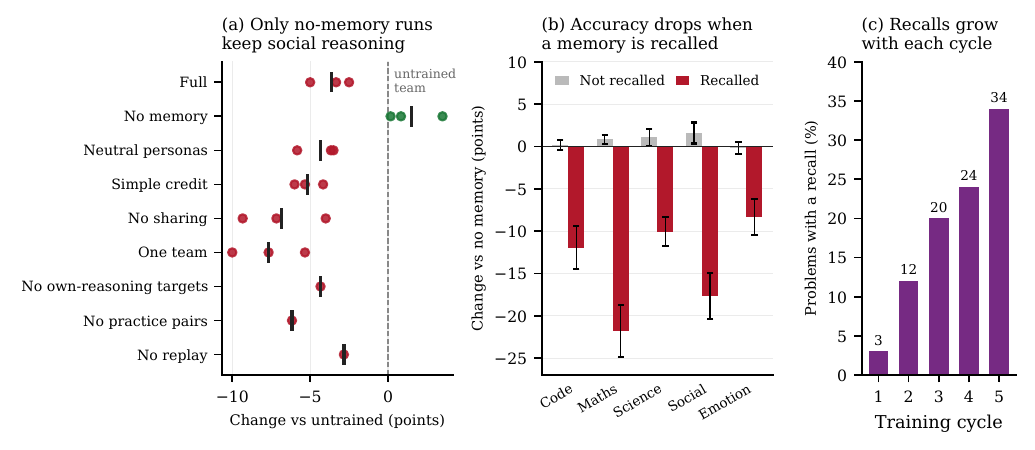}
\caption{\textbf{Accuracy drops where memory recalls a past problem.} (a)~Social IQa accuracy of each trained run minus that of the
untrained team (dashed line at zero); each dot is one run and the black tick the
mean of a condition. Every run with memory (red) ends below the untrained team,
and the three runs without memory (green) end at or above it. (b)~On the same
benchmark questions, accuracy of runs with memory minus accuracy of runs
without memory. Gray bars show questions with no recall, where the runs do
equally well. Red bars show questions with a recall, where runs with memory are
8--22 points worse. Error bars show one standard error over questions.
(c)~Share of practice problems on which memory recalls a past problem, by
training cycle.}
\label{fig:memory}
\end{figure}

\subsection{Recalling past problems lowers accuracy}
\label{sec:memory}

We expected memory to help most, since recalling a similar problem and what went
wrong last time is one way people avoid repeating a mistake. Instead, removing
memory raises the mean score on all eight benchmarks (Table~\ref{tab:main}), by
2.5 points on average ($p=\npnomemfullavg$ over three seeds per side). The
differences on GSM8K, ARC-Challenge, and Social IQa are individually significant
(Appendix Table~\ref{tab:stats}). The clearest effect is on Social IQa
(Figure~\ref{fig:memory}a). All \nnmemruns{} runs with memory end below the
untrained team, by 2.5 to 10 points, while all three runs without memory end at
or above it. The runs without memory average \nnomemorysiqa\%, against
\nsiqamemruns\% for the runs with memory ($p=\npsiqamem$). With the rule-based grader, the two averages are 67.7\% and 60.8\%.

To find where the harm arises, we compare the same benchmark questions across
runs (Figure~\ref{fig:memory}b). Every run practices on the same problems, so
the same benchmark questions trigger a recall in every run with memory. For
each question, we record whether a recall happened and compare the accuracy of
the runs with memory with that of the three runs without memory. On questions
with no recall, the two are equally accurate, within 1.6 points in every
subject. On questions with a recall, the runs with memory
are less accurate in every subject. The drop is largest on mathematics (21.8
points over \nbmnmathsshown{} questions) and social questions (17.7 points over
\nbmnsocialshown{}), followed by code (11.9 over \nbmncodeshown{}), science (10.0 over \nbmnscienceshown{}), and emotion (8.3 over \nbmnemotionshown{}). Each of these differences has
$p<0.001$ over questions. Both sets of runs answer the same questions, so a
difference in question difficulty cannot explain the gap. Recalls also become more frequent as the memory fills,
from \nmemuseone\% of practice problems in the first cycle to \nmemusefive\% in
the fifth (Figure~\ref{fig:memory}c).

Two observations point to the recalled problems, rather than the trained
weights, as the source of the drop. Scored
alone with a plain prompt and no memory, the trained specialists of the full
system reach \nplainsiqamin--\nplainsiqamax\% on Social IQa. This is above both
the full team (\nteamsiqafull\%) and the untrained team (\nuntrainedsiqa\%). The second observation comes from the replies themselves. We read 70 Social IQa replies by hand
(Appendix~\ref{app:grader}), and nine of them answered a question other than the
one asked. All nine came from runs with memory, and in each case the reply
answered one of the past problems that memory had recalled for that question.
One question, for example, described Bailey's family in a car accident while
Bailey was at a friend's house. Memory recalled a practice problem in which
Jesse had lost the car keys and Bailey checked Jesse's pockets, and the reply
explained how to search for lost car keys.

\subsection{Other ablations}
\label{sec:other}

The remaining ablations change little beyond the pattern above
(Figure~\ref{fig:ablations}). Simple credit, in which every specialist learns
from its own correct answers, gives results similar to the full credit rules
but a larger drop on Social IQa. Two teams that do not
share and a single team without a partner match the full system on most
benchmarks and lose more on Social IQa. With three seeds per condition, these
differences are small against the spread between seeds. The one-seed ablations
(no own-reasoning targets, no practice pairs, and no replay) fall within the
spread of the three-seed conditions, and we draw no conclusions from them.

\section{Discussion}
\label{sec:discussion}

Measured against the habits we started from, the results are mixed. Trying
several approaches helped, since the four specialists together hold a correct
answer on 84\% of practice problems before training, against 62\% for one
specialist. Choosing among them helped as well, and right-or-wrong feedback on its own picks was enough for the coordinator to beat a vote. Training helped
mainly through this choice and not through better specialists, which suggests
that a small model uses binary feedback more easily for selection than for
reasoning. Trying again after a wrong answer corrected about one wrong first answer in
seven during practice. Remembering past problems hurt. Personas were meant to
make the approaches more distinct but added little.

For several of these observations, our data suggest an explanation but do not
prove it. The coordinator's preference for the creative specialist may form a
loop: a chosen specialist receives more training on correct answers, which may
improve its answers and make it more likely to be chosen again. The creative specialist is the one whose own
accuracy on mathematics rises most during training, which fits this loop. For
memory, the replies that answered a recalled problem suggest that a 1.5 billion
parameter model follows a recalled episode that resembles the new question even
when it describes a different problem. Irrelevant context distracts language
models in a similar way \citep{shi2023distract}, and agents with memory imitate
recalled experiences that resemble their input \citep{xiong2025memory}. Larger
models may ignore a misleading recall. A ReasoningBank-style memory \citep{ouyang2026reasoningbank}, which keeps strategies drawn from many episodes rather than one-problem lessons like those of our pilot version, might also avoid the problem.

For work on language models that keep learning from their own outcomes, two
lessons follow from this study. A model that samples several answers already
holds many correct answers that a vote discards, and training a selector on
binary feedback recovers part of them. A memory that pastes similar past
problems into the prompt can cost accuracy on the questions where it is used, and its
effect should be measured on the questions where it recalls something, not only
on average.

\section{Limitations}
\label{sec:limits}

\begin{enumerate}[leftmargin=*,itemsep=2pt]
\item \textbf{One model.} We test one base model with 1.5 billion parameters.
The memory and persona results in particular may differ for larger models.
\item \textbf{Few seeds.} Three seeds give little power for differences of one
or two points, and the one-seed ablations cannot be separated from noise. We do
not correct for multiple comparisons.
\item \textbf{Missing baselines.} We do not compare with a single model trained
on its own correct answers without the team, with an execution-based selector
for code such as CodeT or MBR-exec, or with a fixed rule in place of the
coordinator. Each would sharpen a claim we make: how much of the gain needs the
team, how much of the lead on code comes from execution, and how much the
coordinator's learning adds.
\item \textbf{Grading.} Social IQa and EmoBench are graded by xVerify outside
its training data. The rule-based grader agrees on 97.9\% of Social IQa answers
and supports the same conclusions, but our hand check covers 70 replies. Code
is scored on the original tests of each benchmark, not on the extra EvalPlus
tests.
\item \textbf{One memory design.} Our memory recalls whole episodes by
similarity of text. A memory that filters recalls by usefulness, or one that stores lessons drawn from many episodes, might behave differently.
\item \textbf{Interrupted runs.} Several runs were resumed after interruptions.
Resuming restores the saved state exactly, but the random order of later
sampling differs from that of an uninterrupted run.
\end{enumerate}

\section{Conclusion}

We built a team from one language model that tries several approaches to each
problem, chooses among them, recalls past problems, and learns from which of its answers were right. We then removed each part in turn. Binary feedback helped most by
improving how the team chooses among several answers. Without memory, the trained
team improved on every benchmark and reached the highest average of the systems
we tested, through its lead on code. Personas added little, and recalled past
problems lowered accuracy on the questions where they appeared, in some cases by
leading the team to answer the recalled problem instead of the one it was
asked. The question we asked does not depend on model size, but our answers come
from one small model. Testing them on larger models would show how far they
generalize.

\section*{Acknowledgments}

AI tools (Claude, Anthropic) assisted with drafting and editing the text,
checking references, and preparing figures. The author designed the study, ran
all experiments, verified every result and reference, and takes full
responsibility for the content.

\bibliography{refs}
\bibliographystyle{tmlr}

\appendix
\raggedbottom

\section{Training and evaluation settings}
\label{app:settings}

\begin{table}[H]
\centering
\small
\caption{\textbf{Settings shared by all runs.}}
\begin{tabular}{ll}
\toprule
Base model & Qwen2.5-1.5B-Instruct, served with vLLM 0.10.2 \\
Adapters & LoRA rank 16, $\alpha=32$, one per specialist and coordinator per team \\
Sampling & specialists at temperature 0.6, coordinator at 0.3 \\
Training & DPO with TRL, $\beta=0.1$, likelihood weight 1.0, learning rate $2\times10^{-5}$, 3 epochs, \\
& batch size 1 with 2 accumulation steps, maximum length 3072 tokens \\
Training set & at least 4 pairs; replayed pairs and own-answer pairs each up to half the new pairs \\
Rollback & a team whose held-out accuracy falls 10 points below its best discards that cycle's adapters \\
Practice & 100 problems per team per cycle (25 per subject), at most 3 attempts each \\
Code checks & the problem's example test and 6 test inputs written by the team, 10\,s time limit \\
Memory & bge-small-en-v1.5 embeddings, up to 3 episodes, per-subject cut-off, 2,000 episodes per team \\
Held-out practice & 25 problems per subject, 2 samples each, after every cycle \\
Benchmarks & full HumanEval and MBPP; 300-question subsets of the others (EmoBench-EA 200), seed 0 \\
& one answer per question, code on original tests \\
Grader & xVerify-3B-Ia and a rule-based grader; code by test execution \\
\bottomrule
\end{tabular}
\end{table}

\section{Grader check on Social IQa}
\label{app:grader}

Because xVerify was not trained on Social IQa, we compared it with a rule-based
grader that extracts the chosen option and matches it against the label. Over
the 11,700 Social IQa answers given by the 21 trained runs, the two graders agree
on 97.9\% and disagree on 251. In 232 of the disagreements the rule-based grader
counts the answer as correct and xVerify does not.

We then read a random sample of 70 replies by hand, using the labels of the
validation split. Of 30 replies on which the graders agree, 29 were graded
correctly. The thirtieth answered a different question, and its final option
happened to match the label. Of 40 replies on which the graders disagree,
xVerify was right on 3 and the rule-based grader on 3. In 25 the stated final
option disagreed with the reply's own reasoning, so that neither verdict is
clearly right, and one reply was unclear. The remaining 8 answered a different
question from the one asked, and xVerify marked all 8 as wrong.

Nine replies in the sample therefore answered a question other than the one
asked. All nine came from runs with memory, which provided 61 of the 70 sampled
replies. For each of the nine, we checked the recall logged for that question
and found that the reply answered one of the past problems that memory had
recalled. The Social IQa results in the main text hold under either grader.

\section{Additional results}
\label{app:extra}

\paragraph{Whom the coordinator picks.} Over all held-out practice decisions in
the 21 runs, the coordinator picks the creative specialist on 34\% of social,
35\% of code, 36\% of science, and 40\% of mathematics problems. Each of the other
three specialists is picked on 15--30\% of problems in each subject.

\paragraph{Specialists on held-out practice problems.} After five cycles,
averaged over the 39 teams in the 21 runs, the creative specialist alone gains
5.1 points on mathematics, the most of the four, and 5.0 on social questions.
The empathetic specialist gains 6.2 points on social questions, and the
skeptical specialist loses 4.0 points on code and 4.1 on mathematics.

\begin{figure}[H]
\centering
\includegraphics[width=\linewidth]{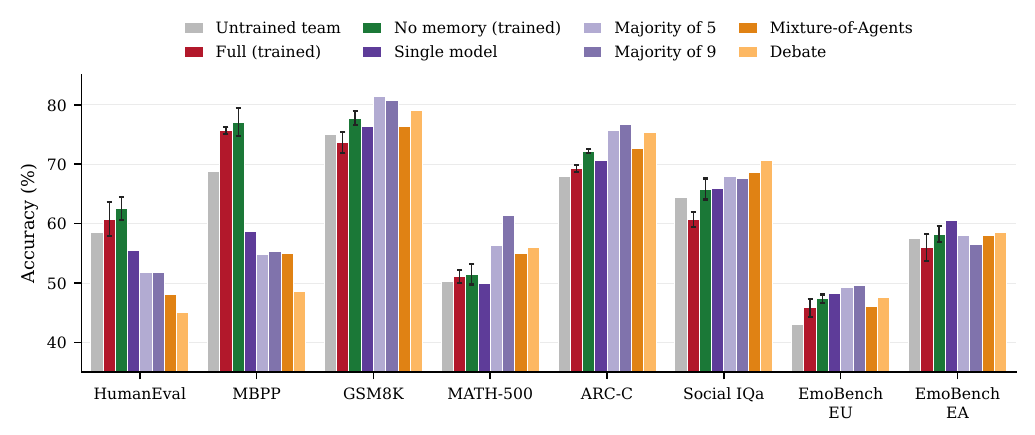}
\caption{\textbf{The trained teams lead on code, and voting leads on mathematics
and science.} Accuracy of the untrained and trained teams against standard
multi-call methods on the same base model (the data of Table~\ref{tab:main}).
Error bars show the standard deviation over three seeds.}
\label{fig:main}
\end{figure}

\begin{figure}[H]
\centering
\includegraphics[width=\linewidth]{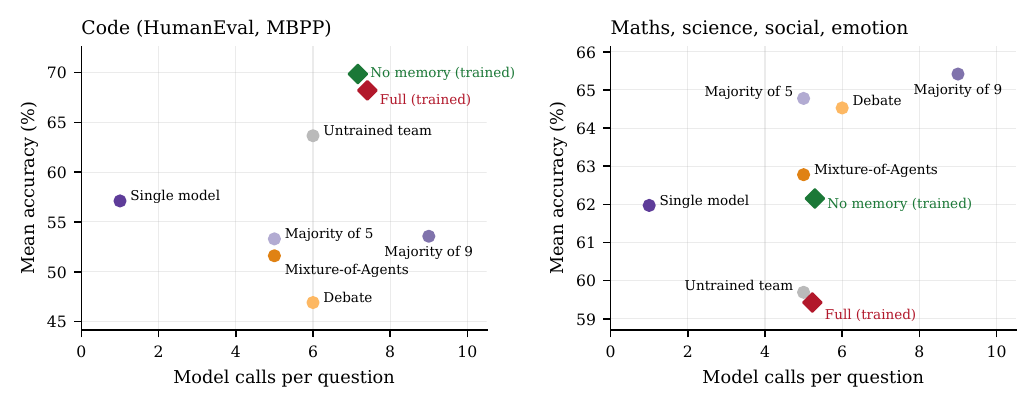}
\caption{\textbf{Accuracy against cost.} Mean accuracy against model calls per
question. On code the trained teams are more accurate than every baseline with
fewer calls than nine-sample voting. On the other benchmarks majority voting is
more accurate.}
\label{fig:cost}
\end{figure}

\begin{figure}[H]
\centering
\includegraphics[width=\linewidth]{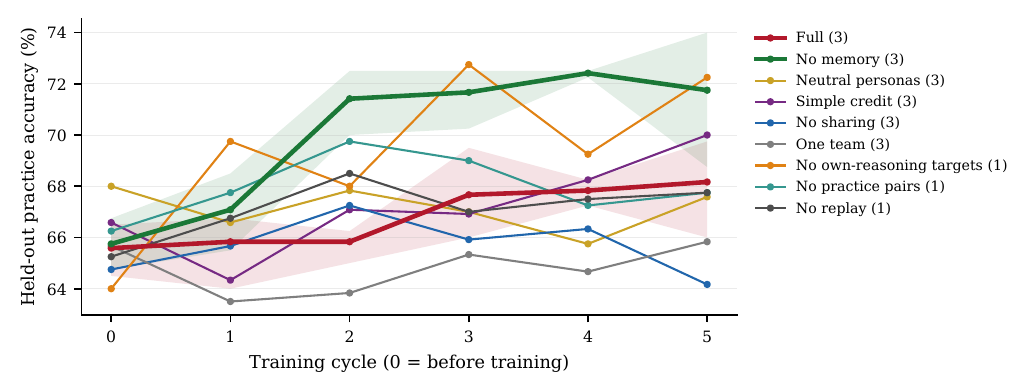}
\caption{\textbf{Learning curves.} Team accuracy on 100 held-out practice
problems after every training cycle, mean over seeds. Bands show the range over
seeds for the full system and the no-memory ablation.}
\label{fig:curves}
\end{figure}

\begin{table}[H]
\centering
\small
\caption{\textbf{Statistical tests.} Welch's $t$-test over seeds for
differences between conditions, one-sample $t$-test against a single baseline
run, and paired $t$-test over runs for the coordinator.}
\label{tab:stats}
\input{tables/stats}
\end{table}

\begin{table}[H]
\centering
\scriptsize
\setlength{\tabcolsep}{3pt}
\caption{\textbf{Specialists alone} on each benchmark, averaged over the three
full-system runs (accuracy, \%).}
\label{tab:specialists}
\input{tables/specialists}
\end{table}

\begin{table}[H]
\centering
\scriptsize
\setlength{\tabcolsep}{3pt}
\caption{\textbf{Every run.} Team accuracy (\%) for each seed.}
\label{tab:seeds}
\resizebox{\linewidth}{!}{\input{tables/seeds}}
\end{table}

\end{document}

%% file: numbers.tex
\newcommand{\nbmncodeshown}{92}

\newcommand{\nbmnemotionshown}{94}

\newcommand{\nbmnmathsshown}{76}

\newcommand{\nbmnscienceshown}{125}

\newcommand{\nbmnsocialshown}{128}

\newcommand{\ncoorddeltafinal}{3.7}

\newcommand{\ncoordfinal}{68.1}
\newcommand{\ncoordstart}{65.9}
\newcommand{\ncoordwins}{20}

\newcommand{\ncurvefullend}{68.2}
\newcommand{\ncurvefullstart}{65.6}
\newcommand{\ncurvenomemend}{71.8}
\newcommand{\ncurvenomemstart}{65.8}

\newcommand{\ndebatesixhumaneval}{45.1}

\newcommand{\ndebatesixmbpp}{48.7}

\newcommand{\nfullarcchallenge}{69.3}

\newcommand{\nfullavg}{61.6}
\newcommand{\nfullcalls}{5.8}

\newcommand{\nfullgsmeightk}{73.7}

\newcommand{\nfullhumaneval}{60.8}

\newcommand{\nfullmathfivehundred}{51.1}

\newcommand{\nfullmbpp}{75.7}

\newcommand{\nheadroom}{21}
\newcommand{\nlogicalcodetrained}{48.0}
\newcommand{\nlogicalcodeuntrained}{54.7}

\newcommand{\nmajfinal}{64.4}

\newcommand{\nmajorityninearcchallenge}{76.7}
\newcommand{\nmajoritynineavg}{62.5}

\newcommand{\nmajorityninegsmeightk}{80.7}
\newcommand{\nmajorityninehumaneval}{51.8}
\newcommand{\nmajorityninemathfivehundred}{61.3}
\newcommand{\nmajorityninembpp}{55.3}

\newcommand{\nmajstart}{67.0}
\newcommand{\nmemusefive}{34}
\newcommand{\nmemuseone}{3}

\newcommand{\nmoafivehumaneval}{48.2}

\newcommand{\nmoafivembpp}{55.0}

\newcommand{\nnmemruns}{18}

\newcommand{\nnomemoryavg}{64.1}

\newcommand{\nnomemorysiqa}{65.8}

\newcommand{\noraclefinal}{81.2}
\newcommand{\npcoord}{2.5\times10^{-7}}

\newcommand{\nplainsiqamax}{67.6}
\newcommand{\nplainsiqamin}{66.5}
\newcommand{\npnomemfullavg}{0.057}
\newcommand{\npsiqamem}{0.0086}
\newcommand{\nrandfinal}{59.1}

\newcommand{\nsiqamemruns}{59.0}

\newcommand{\nsplitcodecoord}{92.4}

\newcommand{\nsplitcodemaj}{63.0}
\newcommand{\nsplitmathscoord}{76.0}
\newcommand{\nsplitmathscoordstart}{56.4}
\newcommand{\nsplitmathsmaj}{74.8}
\newcommand{\nsplitreasoningcoord}{59.2}

\newcommand{\nsplitreasoningmaj}{61.3}
\newcommand{\nsplitsocialcoord}{62.7}

\newcommand{\nsplitsocialmaj}{59.0}
\newcommand{\nteamsiqafull}{60.7}

\newcommand{\nuntrainedavg}{60.7}

\newcommand{\nuntrainedmbpp}{68.8}
\newcommand{\nuntrainedsiqa}{64.3}

%% file: tables/conditions.tex
\begin{tabular}{llc}
\toprule
Condition & What changes & Seeds \\
\midrule
Full & Two teams, personas, memory, credit rules, sharing, replay & 3 \\
No memory & Episodic memory off & 3 \\
Neutral personas & Same four specialists with neutral prompts & 3 \\
Simple credit & Every specialist trains on its own right answers only & 3 \\
No sharing & Two teams that do not exchange found answers & 3 \\
One team & One team (no partner) & 3 \\
No own-reasoning targets & Trains on the finder's reply instead of its own reasoning & 1 \\
No practice pairs & No pairs from its own correct answers in every subject & 1 \\
No replay & No pairs from earlier cycles & 1 \\
\midrule
Untrained team & The full system before any training & 1 \\
Single model & Same base model, 1 call & 1 \\
Majority of 5 & Same base model, 5 samples, vote & 1 \\
Majority of 9 & Same base model, 9 samples, vote & 1 \\
Mixture-of-Agents & Same base model, MoA, 4 proposers + aggregator & 1 \\
Debate & Same base model, 3 agents, 2 rounds & 1 \\
\bottomrule
\end{tabular}

%% file: tables/main.tex
\begin{tabular}{lccccccccc}
\toprule
& \multicolumn{2}{c}{Code} & \multicolumn{2}{c}{Maths} & Science & Social & \multicolumn{2}{c}{Emotion} & \\
\cmidrule(lr){2-3}\cmidrule(lr){4-5}\cmidrule(lr){6-6}\cmidrule(lr){7-7}\cmidrule(lr){8-9}
System & HumanEval & MBPP & GSM8K & MATH-500 & ARC-C & SIQA & EmoBench-EU & EmoBench-EA & Avg. \\
\midrule
Untrained team & 58.5 & 68.8 & 75.0 & 50.3 & 68.0 & 64.3 & 43.0 & 57.5 & 60.7 \\
\midrule
Single model & 55.5 & 58.7 & 76.3 & 50.0 & 70.7 & 66.0 & 48.3 & \textbf{60.5} & 60.8 \\
Majority of 5 & 51.8 & 54.8 & \textbf{81.3} & \underline{56.3} & \underline{75.7} & 68.0 & \underline{49.3} & 58.0 & 61.9 \\
Majority of 9 & 51.8 & 55.3 & \underline{80.7} & \textbf{61.3} & \textbf{76.7} & 67.7 & \textbf{49.7} & 56.5 & 62.5 \\
Mixture-of-Agents & 48.2 & 55.0 & 76.3 & 55.0 & 72.7 & \underline{68.7} & 46.0 & 58.0 & 60.0 \\
Debate & 45.1 & 48.7 & 79.0 & 56.0 & 75.3 & \textbf{70.7} & 47.7 & 58.5 & 60.1 \\
\midrule
\rowcolor{ours}Full (3) & 60.8$_{\pm2.9}$ & 75.7$_{\pm0.6}$ & 73.7$_{\pm1.8}$ & 51.1$_{\pm1.1}$ & 69.3$_{\pm0.6}$ & 60.7$_{\pm1.3}$ & 45.8$_{\pm1.5}$ & 56.0$_{\pm2.2}$ & 61.6$_{\pm0.2}$ \\
\rowcolor{ours}No memory (3) & 62.6$_{\pm2.0}$ & 77.1$_{\pm2.4}$ & 77.8$_{\pm1.2}$ & 51.5$_{\pm1.7}$ & 72.2$_{\pm0.3}$ & 65.8$_{\pm1.8}$ & 47.4$_{\pm0.7}$ & 58.2$_{\pm1.4}$ & 64.1$_{\pm1.1}$ \\
Neutral personas (3) & 60.6$_{\pm1.2}$ & 74.4$_{\pm2.9}$ & 72.1$_{\pm1.5}$ & 52.5$_{\pm1.5}$ & 69.6$_{\pm1.8}$ & 60.0$_{\pm1.3}$ & 46.2$_{\pm1.3}$ & 57.4$_{\pm0.6}$ & 61.6$_{\pm0.4}$ \\
Simple credit (3) & \underline{63.0$_{\pm2.6}$} & 75.0$_{\pm2.6}$ & 74.4$_{\pm1.0}$ & 51.8$_{\pm1.3}$ & 67.7$_{\pm0.4}$ & 59.2$_{\pm0.9}$ & 46.4$_{\pm1.4}$ & 55.9$_{\pm1.7}$ & 61.7$_{\pm0.5}$ \\
No sharing (3) & 60.2$_{\pm1.0}$ & 73.5$_{\pm1.3}$ & 73.1$_{\pm0.4}$ & 52.2$_{\pm1.7}$ & 68.1$_{\pm0.4}$ & 57.5$_{\pm2.7}$ & 44.5$_{\pm2.9}$ & 57.1$_{\pm1.9}$ & 60.8$_{\pm0.8}$ \\
One team (3) & 62.2$_{\pm2.2}$ & 73.1$_{\pm0.7}$ & 73.3$_{\pm0.7}$ & 50.0$_{\pm0.3}$ & 69.0$_{\pm1.2}$ & 56.7$_{\pm2.3}$ & 44.8$_{\pm1.3}$ & 56.5$_{\pm5.0}$ & 60.7$_{\pm0.8}$ \\
No own-reasoning targets (1) & \textbf{65.2} & \textbf{77.2} & 75.0 & 55.5 & 69.8 & 60.0 & 45.5 & 56.0 & 63.0 \\
No practice pairs (1) & 61.6 & 75.9 & 71.3 & 50.0 & 67.8 & 58.2 & 46.2 & \underline{58.8} & 61.2 \\
No replay (1) & 62.2 & \textbf{77.2} & 74.2 & 52.7 & 67.2 & 61.5 & 45.8 & 54.8 & 61.9 \\
\bottomrule
\end{tabular}

%% file: tables/stats.tex
\begin{tabular}{lrr}
\toprule
Comparison & Difference (points) & $p$ \\
\midrule
No memory $-$ Full, HumanEval & +1.8 & 0.423 \\
No memory $-$ Full, MBPP & +1.5 & 0.397 \\
No memory $-$ Full, GSM8K & +4.1 & 0.039 \\
No memory $-$ Full, MATH-500 & +0.4 & 0.731 \\
No memory $-$ Full, ARC-C & +2.9 & 0.004 \\
No memory $-$ Full, SIQA & +5.1 & 0.018 \\
No memory $-$ Full, EmoBench-EU & +1.6 & 0.207 \\
No memory $-$ Full, EmoBench-EA & +2.2 & 0.224 \\
No memory $-$ Full, average & +2.5 & 0.057 \\
No memory $-$ all runs with memory, SIQA & +6.8 & 0.009 \\
Full $-$ Majority of 9, MBPP & +20.4 & <0.001 \\
Full $-$ Majority of 9, HumanEval & +8.9 & 0.033 \\
No memory $-$ Majority of 9, MBPP & +21.8 & 0.004 \\
No memory $-$ Majority of 9, HumanEval & +10.8 & 0.011 \\
Coordinator $-$ majority vote, cycle 5 (21 runs, paired) & +3.7 & <0.001 \\
\bottomrule
\end{tabular}

%% file: tables/specialists.tex
\begin{tabular}{llcccccccc}
\toprule
Specialist & Setting & HumanEval & MBPP & GSM8K & MATH-500 & ARC-C & SIQA & EmoBench-EU & EmoBench-EA \\
\midrule
Logical & untrained, persona & 49.4 & 60.1 & 71.0 & 46.3 & 67.7 & 63.3 & 42.7 & 57.5 \\
 & untrained, no persona & 55.5 & 62.2 & 76.0 & 47.3 & 71.7 & 67.3 & 46.0 & 59.5 \\
 & trained, persona & 41.7 & 54.4 & 69.2 & 41.7 & 70.3 & 64.6 & 45.6 & 54.9 \\
 & trained, no persona & 49.0 & 58.7 & 70.2 & 46.6 & 72.7 & 68.3 & 50.1 & 56.8 \\
 & trained weights, plain & 50.3 & 55.4 & 73.3 & 47.6 & 71.6 & 66.5 & 48.8 & 56.9 \\
\midrule
Creative & untrained, persona & 43.3 & 60.1 & 72.3 & 48.0 & 68.7 & 62.7 & 43.0 & 56.0 \\
 & untrained, no persona & 49.4 & 64.3 & 74.7 & 47.3 & 70.3 & 67.7 & 44.7 & 57.5 \\
 & trained, persona & 44.5 & 51.5 & 71.9 & 48.8 & 71.1 & 65.4 & 46.7 & 58.2 \\
 & trained, no persona & 44.6 & 54.1 & 74.4 & 50.2 & 72.3 & 67.7 & 48.9 & 57.6 \\
 & trained weights, plain & 46.6 & 54.2 & 72.7 & 48.9 & 71.3 & 67.2 & 46.7 & 57.8 \\
\midrule
Skeptical & untrained, persona & 45.7 & 55.6 & 67.3 & 43.7 & 65.7 & 65.0 & 38.7 & 55.5 \\
 & untrained, no persona & 48.8 & 64.3 & 74.7 & 50.7 & 73.7 & 69.3 & 48.0 & 58.0 \\
 & trained, persona & 44.7 & 52.8 & 69.3 & 40.9 & 67.7 & 63.2 & 43.3 & 56.6 \\
 & trained, no persona & 50.4 & 58.7 & 69.8 & 47.2 & 72.0 & 66.0 & 50.3 & 58.0 \\
 & trained weights, plain & 51.4 & 55.4 & 72.6 & 47.3 & 72.6 & 66.8 & 48.8 & 58.1 \\
\midrule
Empathetic & untrained, persona & 46.3 & 59.5 & 74.0 & 47.7 & 67.0 & 66.0 & 44.7 & 59.0 \\
 & untrained, no persona & 48.8 & 59.5 & 74.7 & 44.7 & 70.0 & 67.0 & 49.7 & 56.5 \\
 & trained, persona & 47.0 & 59.3 & 72.6 & 44.3 & 74.2 & 65.7 & 53.2 & 57.9 \\
 & trained, no persona & 46.5 & 59.0 & 72.7 & 45.4 & 75.9 & 67.4 & 53.2 & 57.7 \\
 & trained weights, plain & 47.9 & 55.5 & 72.5 & 48.8 & 77.1 & 67.6 & 53.9 & 57.6 \\
\bottomrule
\end{tabular}

%% file: tables/seeds.tex
\begin{tabular}{lcccccccccc}
\toprule
Condition & Seed & HumanEval & MBPP & GSM8K & MATH-500 & ARC-C & SIQA & EmoBench-EU & EmoBench-EA & Avg. \\
\midrule
Full & 1 & 60.7 & 75.0 & 75.5 & 52.0 & 69.8 & 61.8 & 44.3 & 55.2 & 61.8 \\
Full & 2 & 57.9 & 75.9 & 73.7 & 49.8 & 68.7 & 59.3 & 47.3 & 58.5 & 61.4 \\
Full & 3 & 63.7 & 76.1 & 71.8 & 51.3 & 69.3 & 61.0 & 45.8 & 54.2 & 61.7 \\
No memory & 1 & 64.0 & 79.0 & 79.2 & 53.5 & 71.8 & 67.8 & 46.8 & 59.5 & 65.2 \\
No memory & 2 & 60.4 & 74.5 & 77.2 & 50.7 & 72.2 & 65.2 & 47.2 & 56.7 & 63.0 \\
No memory & 3 & 63.4 & 77.9 & 77.0 & 50.3 & 72.5 & 64.5 & 48.2 & 58.5 & 64.0 \\
Neutral personas & 1 & 59.5 & 77.1 & 71.0 & 50.8 & 67.7 & 58.5 & 47.3 & 57.5 & 61.2 \\
Neutral personas & 2 & 61.9 & 74.7 & 71.3 & 52.8 & 69.7 & 60.7 & 46.5 & 56.7 & 61.8 \\
Neutral personas & 3 & 60.4 & 71.3 & 73.8 & 53.8 & 71.3 & 60.8 & 44.8 & 58.0 & 61.8 \\
Simple credit & 1 & 64.0 & 78.0 & 73.8 & 50.5 & 67.2 & 58.3 & 45.0 & 57.8 & 61.8 \\
Simple credit & 2 & 64.9 & 73.0 & 75.5 & 53.0 & 68.0 & 60.2 & 47.8 & 54.5 & 62.1 \\
Simple credit & 3 & 60.1 & 74.1 & 73.8 & 52.0 & 67.8 & 59.0 & 46.3 & 55.5 & 61.1 \\
No sharing & 1 & 59.5 & 74.9 & 73.5 & 54.2 & 68.5 & 60.3 & 45.0 & 57.5 & 61.7 \\
No sharing & 2 & 61.3 & 73.0 & 73.0 & 51.5 & 67.7 & 55.0 & 47.2 & 55.0 & 60.5 \\
No sharing & 3 & 59.8 & 72.5 & 72.7 & 51.0 & 68.0 & 57.2 & 41.3 & 58.8 & 60.1 \\
One team & 1 & 64.6 & 73.0 & 74.0 & 49.7 & 68.3 & 54.3 & 45.3 & 51.5 & 60.1 \\
One team & 2 & 60.4 & 72.5 & 73.3 & 50.0 & 70.3 & 56.7 & 43.3 & 56.5 & 60.4 \\
One team & 3 & 61.6 & 73.8 & 72.7 & 50.3 & 68.3 & 59.0 & 45.7 & 61.5 & 61.6 \\
No own-reasoning targets & 1 & 65.2 & 77.2 & 75.0 & 55.5 & 69.8 & 60.0 & 45.5 & 56.0 & 63.0 \\
No practice pairs & 1 & 61.6 & 75.9 & 71.3 & 50.0 & 67.8 & 58.2 & 46.2 & 58.8 & 61.2 \\
No replay & 1 & 62.2 & 77.2 & 74.2 & 52.7 & 67.2 & 61.5 & 45.8 & 54.8 & 61.9 \\
\bottomrule
\end{tabular}